\documentclass[10pt,twocolumn,letterpaper]{article}

 \usepackage[pagenumbers]{cvpr} 

\usepackage{cuted} 

\usepackage{currfile} 

\usepackage{caption} 
\definecolor{cvprblue}{rgb}{0.21,0.49,0.74}
\usepackage[pagebackref,breaklinks,colorlinks,allcolors=cvprblue]{hyperref}
\usepackage{makecell}
\usepackage{multirow}
\usepackage[table]{xcolor}
\usepackage{algorithm}
\usepackage{algorithmic}
\usepackage{arydshln}
\usepackage{float}

\def\confName{CVPR}
\def\confYear{2027}

\title{Failure Channel Exclusion is All Network Pruning Methods Need}

\author{
	Yuchen Liu$^{1}$, Feihu~Huang$^{1,2}$\thanks{Feihu Huang is the corresponding author.}\\
	1.College of Computer Science and Technology, Nanjing University of Aeronautics and Astronautics,\\
	211106, Nanjing, China. \\
	2.MIIT Key Laboratory of Pattern Analysis and Machine Intelligence,\\
	211106, Nanjing, China. \\
	{\tt\small huangfeihu2018@gmail.com}
}

\begin{document}
\maketitle
\begin{abstract}
Recent research on network pruning has shown that visual models can eliminate a large number of parameters without compromising performance. However, the existing pruning methods still struggle with static channel importance assessments that fail to capture output behavior of each layer. In this paper, thus, we design a novel Failure Channel Exclusion (FCE) strategy by monitoring  output of each layer for 
the network pruning methods to improve their performances. 
Specifically, we first performed an analysis of the activation outputs at each layer of the network, and then classified them into three categories: all-zero, non-zero, and mixed (zero/non-zero alternation), and finally removed components that consistently output zero, which allows removing model structure without affecting accuracy.  
Based on this strategy, we propose a pruning framework suitable for a variety of visual models, including convolutional neural networks (CNNs) and vision transformers (ViTs). Recently, most of 
existing pruning methods overlook layer-wise differences. To fill this gap, we further propose an Effective-Rank Heavy-Tail Pruning (ERHTP) method based on the heavy-tailed self-regularization theory.
Without exception, our ERHTP method can also improve its performance by using our FCE strategy. 
 Empirical results across CIFAR-10, CIFAR-100 and ImageNet show that our method maintains good accuracy at middle to high pruning rates across a variety of visual models, including VGGNets, ResNets, MobileNet-V2, and DeiTs.

\end{abstract}    
\section{Introduction}
\label{sec:intro}

\begin{figure*}[t]
\centering
\includegraphics[width=1.0\textwidth]{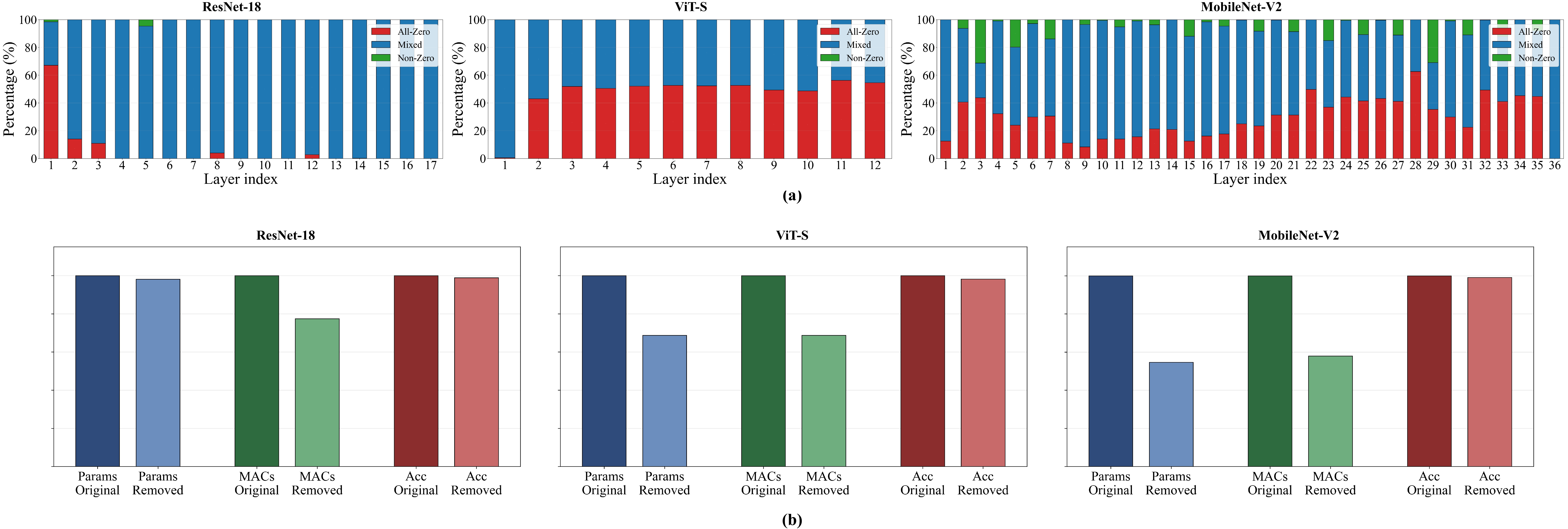}
\caption{Visual experiment of activation outputs across multiple visual models. (a) Statistics on layer-wise activation outputs for ResNet-18, MobileNet-V2, and ViT-S; (b) Comparison of the number of parameters, MACs, and accuracy for the three models before and after removing failure channels.}
\label{fig1}
\end{figure*}

Over the past few years, the expansion in the scale of Deep Neural Networks (DNNs) has significantly advanced the field of computer vision \cite{Alex1, Redmon2, Kirillov3}. Among them, the two main paradigms of visual models, Convolutional Neural Networks (CNNs) and Visual Transformers (ViTs), have achieved success across a wide range of tasks by residual connections \cite{He5} and attention mechanisms \cite{Zhai7}. However, training and inference for these large-scale models are very costly and consume a significant amount of energy, which is particularly evident in resource-constrained scenarios.

To tackle the above challenges, many works \cite{Wu9, Han10, Liu11} attempt to compress the parameters and size of DNNs. Pruning is a popular topic of model compression, including unstructured weight pruning and structured pruning methods. Compared to unstructured weight pruning, structured pruning (i.e., channel pruning) is more friendly to device and achieves savings in computational and storage costs without requiring any post-processing steps.  In this paper, thus, we focus on structured pruning for visual models. Recent works \cite{Tang14, Gao15, Wu16, Yu17} have demonstrated a significant parameters reduction with negligible performance loss. Yet there has not been much research attempting to determine the optimal timing for pruning prior to the pruning process. Although the lottery ticket hypothesis \cite{Frankle19} and existing research \cite{Liu20} have demonstrated that optimal sub-networks often exist within over-parameterized networks, we believe that treating all structures equally and performing importance assessments, whether using magnitude-based \cite{Han21}, feature map-based \cite{Lin13}, gated-based \cite{Gao41} or optimization-based \cite{Gao24} methods, is not elegant. 

To support our argument, we analyzed a number of pre-trained models. Surprisingly, we found that the activation functions commonly used today exhibit three distinct characteristics in their outputs across all samples in over-parameterized models: \textbf{(1)} \textit{All-Zero}, \textbf{(2)} \textit{Non-Zero}, and \textbf{(3)} \textit{Mixed (zero/non-zero alternation)}, and these patterns become increasingly pronounced as the model structure (width \& depth) expands, in Fig. \ref{fig1}(a). These empirical results further confirm that the existing pruning methods directly pruning pre-trained models lacks examine. Based on this interesting finding, we venture to speculate whether it is possible to remove the all-zero structure without loss of performance. In Fig. \ref{fig1}(b), we present experimental results showing that, in both CNNs and ViTs, fine-tuning for only 10\% of the standard training after removing these channels does not decrease accuracy. We consider it more reasonable to perform standard pruning tasks on this basis, as it effectively prevents all structural components from being treated unequally. 

What is more, as shown in Tab. \ref{tab:intro}, we selected three recently pruning algorithms with open-source code, followed their respective configurations, and conducted detailed experiments under different sparsity settings to demonstrate the effectiveness of our failure channel exclusion (FCE). Specifically, FCE continues to deliver benefits as the sparsity ratio varies from moderate to high. For example, when applied to the ResNet-56 with DepGraph pruning method, performance improvements range from 0.16\% to 0.30\%  as the sparsity rate increases from 0.3 to 0.7. Thus, when implementing the pruning algorithm, analyzing and removing channels that consistently die can effortlessly reduce the performance gap between the original and pruned model.

\begin{table}[!htbp]
  \renewcommand\arraystretch{1.5}
  \caption{Comparison results of different pruning methods on ResNet-56 for CIFAR-10 and VGG-19 for CIFAR-100,  without and with FCE.}
  \label{tab:intro}
  \centering
  \begin{tabular*}{\columnwidth}{l @{\extracolsep{\fill}} c c c}
    \toprule
    \multicolumn{4}{l}{\textbf{ResNet-56}} \\
    \cmidrule{1-4}
    \multirow{2}{*}{Method} &
      \multicolumn{3}{c}{Sparsity Rate} \\
    \cmidrule(lr){2-4}
      & 0.30 & 0.50 & 0.70 \\
    \midrule
    FPGM~\cite{He12} & 93.60 & 92.98 & 92.54 \\
    \textbf{FPGM~\(_{\text{w/ FCE}}\)}   & \textbf{93.94} & \textbf{93.51} & \textbf{92.80} \\
    \cdashline{1-4}
    LAMP~\cite{Lee77} & 93.49 & 93.25 & 92.55 \\
    \textbf{LAMP~\(_{\text{w/ FCE}}\)}   & \textbf{93.65} & \textbf{93.62} & \textbf{92.72} \\
    \cdashline{1-4}
    DepGraph~\cite{Fang76} & 93.88 & 93.59 & 92.52 \\
    \textbf{DepGraph~\(_{\text{w/ FCE}}\)} & \textbf{94.05} & \textbf{93.89} & \textbf{92.68} \\
    \midrule
    \multicolumn{4}{l}{\textbf{VGG-19}} \\
    \cmidrule{1-4}
    \multirow{2}{*}{Method} &
      \multicolumn{3}{c}{Sparsity Rate} \\
    \cmidrule(lr){2-4}
      & 0.50 & 0.65 & 0.80 \\
    \midrule
    FPGM~\cite{He12} & 72.11 & 71.78 & 70.13 \\
    \textbf{FPGM~\(_{\text{w/ FCE}}\)}  & \textbf{72.83} & \textbf{72.79} & \textbf{70.52} \\
    \cdashline{1-4}
    LAMP~\cite{Lee77} & 72.66 & 71.93 & 70.01 \\
    \textbf{LAMP~\(_{\text{w/ FCE}}\)}   & \textbf{72.82} & \textbf{72.17} & \textbf{70.27} \\
    \cdashline{1-4}
    DepGraph~\cite{Fang76} & 73.03 & 72.35 & 70.68 \\
    \textbf{DepGraph~\(_{\text{w/ FCE}}\)} & \textbf{73.24} & \textbf{72.55} & \textbf{71.06} \\
    \bottomrule
  \end{tabular*}
\end{table}

\begin{figure*}[htbp]
\centering
\includegraphics[width=1.0\textwidth]{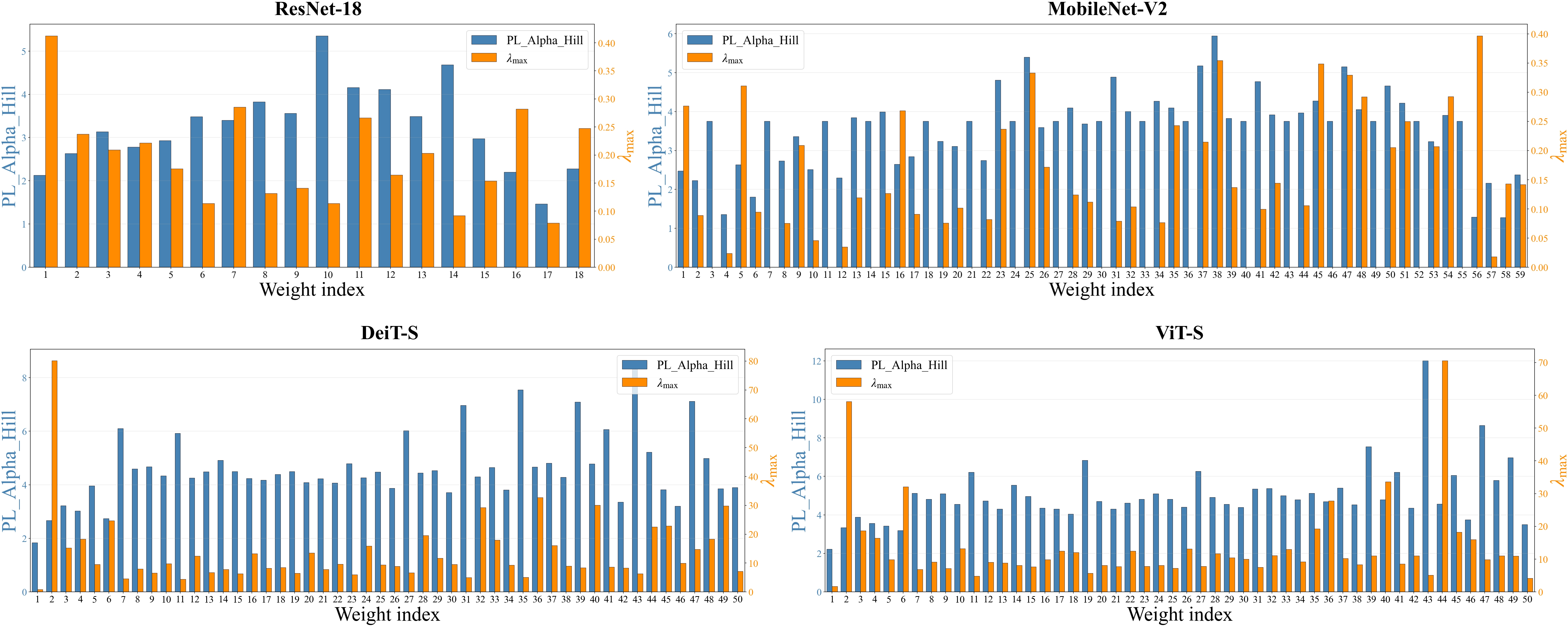}
\caption{Visualization of training quality for multiple vision models, where the blue bars represent the shape metric PL\_Alpha\_Hill metric and the orange bars represent the scale metric maximum singular value $\lambda_{max}$ of the corresponding weight matrix.}
\label{fig2}
\end{figure*}

Additionally, existing pruning methods for visual models typically assign the \textit{sparsity budget} uniformly across all layers, or rely on heuristically designed non-uniform distributions, which makes it difficult to prune complex and diverse models flexibly. For example, Lin \etal \cite{Lin13} propose HRank, which ranks filter importance by the rank of their feature maps and removes filters producing low-rank maps. However, HRank relies on manually designed heuristic sparsity rates per layer across different models. In seeking a more reasonable method to sparsity rate assignments, we were inspired by a series of recent works \cite{Lu25, He27, Zhou28}, including the Heavy-Tailed Self-Regularization (HT-SR) Theory \cite{Martin29, Martin30}. HT-SR analysis the weight matrix of models reveals the relationship between the shape of the characteristic spectrum of weight matrix and the training quality. The conclusions drawn from the above references indicate that strong correlations exist among the entries of the weight matrix in well-trained models, thereby producing an HT structure in the ESD of the layer weight matrix.  Subsequently, the researchers also proposed a method for quantifying HT characteristics by fitting a power law (PL) distribution \cite{Alstott31}, using a metric called \textit{PL\_Alpha\_Hill}. However, we found that using it to guide pruning directly within the visual model poses certain risks. In Fig. \ref{fig2}, we observed the layer-wise results of the PL\_Alpha\_Hill metric for four visual models. It is evident that while the blue bars are non-uniform on a global scale, they are uniform within specific local regions (i.e., MobileNet-V2's 15, 32, 44, and 54 layers). Simple and efficient, from the perspective of scale metric, in Fig. \ref{fig2}, we found that the maximum singular values $\lambda_{max}$ of the weight matrix can be locally calibrated.

\begin{figure*}[t]
\centering
\includegraphics[width=1.0\textwidth]{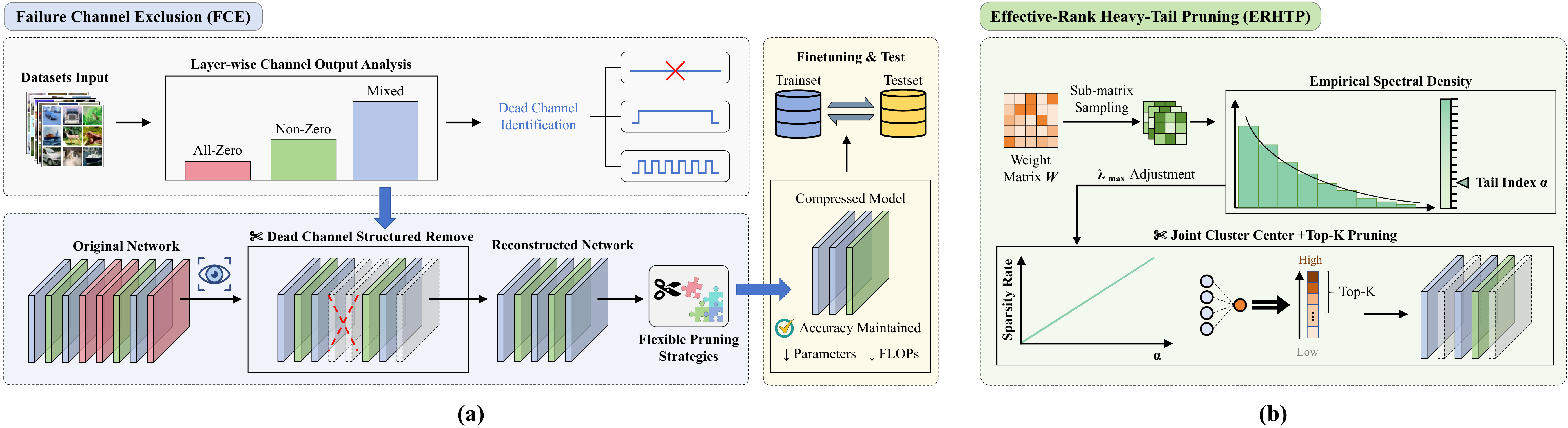}
\caption{The flowchart of FCE strategy and ERHTP pruning method. (a) FCE is designed to analyze the outputs of each layer in the network before pruning is performed and to remove channels that exhibit failure across all samples. (b) ERHTP relies on the HT-SR theory to guide and adjust the hierarchical sparsity of the allocation layer based on the $\lambda_{max}$, while simultaneously achieving effective pruning.}
\label{fig3}
\end{figure*}

To the best of our knowledge, in the context of structured pruning, we are the first work that removes failure channels prior to the pruning process. As illustrated in Fig. \ref{fig3} (a), our study provides a framework that can be flexibly adapted to pruning strategies, and Fig. \ref{fig3} (b) is our ERHTP method. We performed extensive experiments to examine the generalizability of the FCE when applied to visual model pruning, and the pruning effectiveness of ERHTP. The evaluation included tests on a variety of datasets and across multiple network architectures. We summarize our major contributions as follows:

\begin{itemize}
	\item We design a novel Failure Channel Exclusion (FCE) strategy for the network pruning methods to improve their performances. Our empirical analysis reveals that current pruning methods that directly process pre-trained models lack preliminary examination. By analyzing activation outputs, we are able to losslessly remove ineffective structures prior to pruning.
	
	\item We propose a pruning framework suitable for a variety of visual models, including convolutional neural networks (CNNs) and vision transformers (ViTs), based on our FCE strategy.
	
	\item We present an Effective-Rank Heavy-Tail Pruning (ERHTP) method based on the heavy-tailed self-regularization theory. Without exception, our ERHTP method can also improve its performance by using our FCE strategy. 
	
	\item Extensive experiments on CIFAR-10, CIFAR-100, and ImageNet demonstrate that our method attains higher sparse rates than prior methods while reducing the performance gap between the pruned and original models.
\end{itemize}

\section{Proposed Method}
\label{sec:method}

\subsection{Notations and Preliminaries}

To make it easier to understand, we’ll first describe some essential notations. In this paper, we study the pruning problem of visual models, including CNNs and ViTs. \textbf{For CNNs} \cite{Alex1}, we assume a pre-trained model has $L$ convolutional layers, and $C_l$ is the number of $l$-th layer's channels. Let $W_{l}$ denote the filters in $l$-th layer, with $W_{l} \in \mathbb{R}^{C_l \times C_{l-1} \times k_l \times k_l}$, where $C_l$ and $C_{l-1}$ are the number of output channels and input channels and, $k_l$ is the kernel size. Similarly, \textbf{For ViTs} \cite{Dosovitskiy47}, we consider a pre-trained model composed of $L$ transformer blocks. Each block $l$ contains a Multi-Head Attention (MHA) module and a Feed-Forward Network (FFN) module. Let $H_l$ denote the number of heads in the $l$-th block. We define the query, key, value, and output projection matrices for the $h$-th head as $W_Q^{(l,h)}$, $W_K^{(l,h)}$, $W_V^{(l,h)} \in \mathbb{R}^{d \times d_h}$ and $W_O^{(l,h)} \in \mathbb{R}^{d_h \times d}$, where $d$ and $d_h$ are the embedding dimension and dimension of each head, respectively. For the FFN module, let $W_1^{l} \in \mathbb{R}^{d \times e_l}$ and $W_2^{l} \in \mathbb{R}^{e_l \times d}$ denote the projection matrices, where $e_l$ is the hidden dimension, which is typically $4 d$. In general, for a visual model $\mathcal{M}$ with $L$ layers, the structured channel pruning problem can be expressed as:

\begin{align}\label{eq1}
(s_1,s_2,\ldots,s_L)^{*} & = \operatorname*{arg\,min}~\mathcal{L}(\mathcal{M}(s_1,s_2,\ldots,s_L)),\\
& \mathit{s.t.}~\mathcal{P}(\mathcal{M}(s_1,s_2,\ldots,s_L)^{*}) < \mathcal{T}, \nonumber
\end{align}

\noindent where $s_l \in [0,1)$ is the sparsity rate of $l$-th layers, and $\mathcal{L}$ is the loss function. $\mathcal{P}(.)$ represents an evaluator used to determine whether the number of parameters or floating-point operations (FLOPs) for a given combination of sparsity rates $(s_1,s_2,\ldots,s_L)$ satisfy the resource constraints $\mathcal{T}$.

\subsection{Failure Channel Exclusion}

\noindent \textbf{Definition (Failure Channels):} For visual models, including VGGNets \cite{Simonyan48}, ResNets \cite{He5}, MobileNets \cite{Sandler49}, and ViTs \cite{Dosovitskiy47}, the activation function is widely used. Taking \textit{ReLU} as an example, it is well known that its output is a piecewise function, which is identically zero on the negative half-axis and preserves the original value on the positive half-axis. Given a validation set $\mathcal{D}_{val}$ containing $N$ samples, for the \(n\)-th input sample, let $A_{l,n}^{i}$ denote the activation value of the $i$-th channel in the $l$-th layer. Based on the output patterns observed over the dataset $\mathcal{D}_{val}$, we classify each channel into three mutually exclusive categories: (1) \textbf{All-Zero channels}, where $A_{l,n}^{i}=0$ for all $n$; (2) \textbf{Non-Zero channels}, where $A_{l,n}^{i}>0$ for all $n$; and (3) \textbf{Mixed (zero/non-zero alternation) channels}, which contain both positive activations ($\exists A_{l,n_1}^{i}>0$) and zero activations ($\exists A_{l,n_2}^{i}=0$).

This classification method describes the sparsity of channel activation caused by nonlinear functions across all observed samples and spatial locations: channels with constantly zero values remain inactive, channels with constantly non-zero values exhibit dense activation, and channels with mixed activation patterns indicate that their activation patterns depend on the input sample or spatial location. Among these categories, specifically, we define channels whose activation output is consistently zero as failure channels. Accordingly, the number and proportion of failure channels in $l$-th layer are $N_l^{\mathrm{fail}}$. Thus, the failure rate of $l$-th layer can be further defined as:

\begin{equation}\label{eq4}
\rho_l^{\mathrm{fail}}
=\frac{N_l^{\mathrm{fail}}}{C_l},
\end{equation}

\noindent where $C_l$ denotes the number of channels in $l$-th layer. A larger $\rho_l^{\mathrm{fail}}$ indicates that a greater proportion of channels produce no activations. This output-based statistic identifies potentially redundant channels, whose removal prior to structured pruning prevents the subsequent channel importance evaluation from being diluted or distorted.

\subsection{Effective-Rank Heavy-Tail Pruning}

\noindent \textbf{Heavy-Tail Metric:} To assess the heavy-tailedness of the network weights, given a weight matrix $W_l$ of the $l$-th layer, we compute the eigenvalues of its correlation matrix $X_l=W_l^\top W_l$ to obtain the ESD. We then fit a power-law density function $p(\lambda)$ to the heavy-tailed portion of the ESD within the interval $[\lambda_{min}, \lambda_{max}]$, in the form of:

\begin{equation}\label{eq5}
p(\lambda) \propto \lambda^{-\alpha}, \lambda_{\min} < \lambda < \lambda_{\max}.
\end{equation}

To approximate $\alpha$, as \cite{Lu25, Zhou28} mentioned, we use the Hill estimator following the power-law fitting, where a lower value indicates a more pronounced heavy-tailed characteristic. Formally, given the eigenvalues $\{\lambda_i\}_{i=1}^n$ sorted in ascending order, the Hill estimator is defined as:

\begin{equation}\label{eq6}
\mathrm{PL\_Alpha\_Hill} = 1 + \frac{k}{\displaystyle\sum_{i=1}^{k} \ln \frac{\lambda_{n-i+1}}{\lambda_{n-k}}}
\end{equation}

\noindent where $k$ is used to control the cutoff point for the tail fit. In addition, to eliminate aspect ratio bias, we adopted the same strategy as in \cite{Hu50} when actually calculating $\alpha$, we divided the entire matrix into overlapping submatrices with a fixed aspect ratio. In Fig. \ref{fig2}, the $\alpha$ values estimated from various models indicate heterogeneous heavy-tailed behavior across different layers. To ensure a non-uniform distribution of sparsity at both the global and local levels under specific resource constrained sparsity requirements, we reorder the data in ascending order of layer $\alpha$ and formulate layer grouping as an optimal one-dimensional contiguous segmentation problem. We divide the $L$ layers into $K$ groups, and the objective is to minimize the sum of squared errors within each group:

\begin{equation}\label{eq7}
\mathcal{E}(K) = \min_{\mathcal{I}} \sum_{t=1}^{K} \sum_{i \in I_t} (\alpha_{(i)} - \mu_t)^2,
\end{equation}

\noindent where $\mathcal{I} = \{I_1,\ldots,I_K\}$ denotes a partition into contiguous intervals, and $\mu_t$ is the mean exponent of group $I_t$. We solve this problem using dynamic programming and select $K$ refer to Bayesian Information Criterion (BIC) \cite{Schwarz51}:

\begin{equation}\label{eq8}
\mathrm{BIC}(K) = L \ln \frac{\max(\mathcal{E}(K), \varepsilon_0)}{L} + 2K \ln L,
\end{equation}

\noindent where $L$ is the number of layers and $\varepsilon_0$ ensures numerical stability. This procedure adaptively groups layers with similar heavy-tail characteristics without manually specifying group boundaries.

To adjust the sparsity distribution with scale metrics, we estimate the maximum eigenvalue $\lambda_{i,max}$ of each layer and normalize its logarithm within each group $I_t$, yielding $\tilde{\lambda}_i \in [0,1]$. We then calibrate the heavy-tail exponent as:

\begin{equation}\label{eq9}
\alpha_i^{\mathrm{adj}} = \hat{\alpha}_i - \epsilon R_t \left( \tilde{\lambda}_i - \frac{1}{2} \right), \quad i \in I_t,
\end{equation}

\noindent where $R_t$ denotes the exponent range within group $I_t$ and $\epsilon$ is the hyperparameter that controls the calibration strength. This calibration process adaptively adjusts the heavy-tailed index based on the degree of heterogeneity within the group, thereby more accurately determining the sparsity rate for subsequent allocation, as formulated below:

\begin{equation}\label{eq10}
s_l = \eta \left[ s_1 + \frac{\alpha_l^{\text{adj}} - \alpha_{\min}^{\text{adj}}}{\alpha_{\max}^{\text{adj}} - \alpha_{\min}^{\text{adj}}} (s_2 - s_1) \right],
\end{equation}

\noindent where $s_1$ and $s_2$ control the range of sparsity, while $\eta$ acts as a normalization factor to rescale all projected sparsities to meet the target global sparsity level.

\noindent \textbf{Effective-Rank Pruning:} Inspired by the recent widespread use of matrix analysis methods in DNNs \cite{Lu25, Yang54}, we believe that the structural redundancy in large pre-trained models stems from overlaps between structural components. Specifically, we extract the feature maps of each layer and compute the Pearson correlation matrix $R$. To determine the intrinsic number of independent feature directions, we compute the effective rank of $R$ via spectral entropy. Let $\{\lambda_i\}_{i=1}^C$ be the eigenvalues of $R$, normalized as $\hat{\lambda}_i = \lambda_i / \sum_j \lambda_j$ and the effective rank is defined as:

\begin{equation}\label{eq11}
\mathrm{erank}(R) = \exp\left( -\sum_{i=1}^{C} \hat{\lambda}_i \ln \hat{\lambda}_i \right).
\end{equation}

According to the layer-wise sparsity rate $s_l$, we then select the most representative channels rather than relying solely on the magnitude of the weights. Specifically, for each cluster, we first identify the channel with the highest average internal correlation as the cluster center:

\begin{equation}\label{eq12}
c^* = \arg\max_{i \in \mathcal{C}} \frac{1}{|\mathcal{C}|-1} \sum_{j \in \mathcal{C}, j \neq i} R_{ij}.
\end{equation}

After the selected centers of all clusters are retained, the remaining channels are sorted using the Slimming Pruner \cite{Liu11}, which utilizes the scaling parameters of batch normalization, to form a Top-K retained set, thereby preserving the original performance to the greatest extent possible.

\section{Experiments}
\label{sec:experiments}

\subsection{Implementation Details}
In this section, to verify our method, we apply CIFAR-10 \cite{Krizhevsky55}, CIFAR-100 \cite{Krizhevsky55} and ImageNet \cite{Deng56} as benchmarks. For visual models, we choose mainstream models, including VGGNet \cite{Simonyan48}, ResNet \cite{He5}, MobileNet \cite{Sandler49}, ViT \cite{Dosovitskiy47}, and DeiT \cite{Touvron57} models. We use various evaluation metrics to test the pruning performance. All experiments are based on PyTorch \cite{Paszke58}. For CIFAR-10 and CIFAR-100, we use Stochastic Gradient Descend (SGD) optimizer to train the models from scratch for 200 epochs whose learning rate is 0.1, momentum is 0.9, and weight decay is $5\times10^{-4}$. All experiments use the standard data augmentation and preprocessing protocols, as commonly adopted in CIFAR benchmarks. For ImageNet, we directly use the official pre-trained model. After pruning, we reduce the learning rate by $10\times$, and use settings similar to the training stage for fine-tuning. Since most papers do not make their complete experimental code open source, all benchmark comparison results are taken from their own reports to ensure consistency in the comparisons. Additionally, our ERHTP uses a pruned model following FCE by default. We conduct all experiments on a machine fitted with a single NVIDIA RTX 4090 GPU.

\subsection{CIFAR-10 Results}
In Tab. \ref{tab1}, we show the comparative experimental results of ERHTP on CIFAR-10 across ResNet-18/56, MobileNet-V2, and ViT-S. For ResNet-18, compared with OTOv2 and ATO, our method achieves the highest speedup while maintaining the similar accuracy on $\Delta$-Acc. Similarly, for ResNet-56, our method shows superior performance at approximately 55\% FLOPs compression ratios. For example, our method reduces 4.2\% more FLOPs than HRank and improves the accuracy by 0.32\% (ERHTP +0.23\% vs. HRank -0.09\%) and our method improves accuracy by 0.40\% over OCSPruner at a comparable FLOPs and speedup (ERHTP 2.18$\times$ vs. OCSPruner 2.13$\times$). MobileNet-V2 is a lightweight and efficient computational model that is difficult to prune, with pruning rates of around 40\% for all models. For MobileNet-V2, compared to SCOP and DDNP, our method reduces 14.4\% and 11.7\% more FLOPs, but improves the accuracy by 0.74\%. ERHTP achieves the highest compression, compared with the second best method ATO, our method has a 0.41\% improvement in terms of top-1 accuracy (ERHTP +0.74\% vs. ATO +0.33\%).

\begin{table}[!htbp]
  \renewcommand\arraystretch{1.5}
  \caption{Pruning performance on CIFAR-10 is summarized as follows, and + and - denoting a gain or loss relative to the baseline.}
  \label{tab1}
  \centering
  \resizebox{\columnwidth}{!}{%
  \begin{tabular}{l c c c c }
    \toprule
    Method & \makecell{Pruned Acc \\ (\%)} & \makecell{$\Delta$-Acc \\ (\%)} & \makecell{$\downarrow$ FLOPs \\ (\%)} & \makecell{Speedup \\ ($\times$)}\\
    \midrule
       ResNet-18     & 94.36  & -     & - & 1.00 \\
       \cdashline{1-5} 
       OTOv2 \cite{Chen59}                     & 92.86  & -0.16     & 79.7  & 4.93 \\
       ATO  \cite{Wu16}                      & 94.51  & +0.10     & 79.8  & 4.95 \\
       \cdashline{1-5}
       \noalign{\vspace{1.0pt}}   
       \rowcolor{gray!20}
       \textbf{ERHTP\(_{80\%}\)}           & 94.44  & +0.08     & 80.7  & 5.17 \\
    \midrule
       ResNet-56     & 93.42  & -     & - & 1.00 \\
       \cdashline{1-5}
       FPGM \cite{He12}               & 93.49  & -0.10     & 52.6  & 2.11 \\
       HRank  \cite{Lin13}            & 93.17  & -0.09     & 50.0  & 2.00 \\
       DDNP  \cite{Gao62}             & 93.83  & +0.21     & 51.0  & 2.04 \\
       ATO   \cite{Wu16}              & 93.50  & +0.24     & 55.0  & 2.22 \\
       OCSPruner \cite{Ghimire63}     & 93.80  & -0.17     & 53.1  & 2.13 \\
       \cdashline{1-5} 
       \noalign{\vspace{1.0pt}}   
       \rowcolor{gray!20}
       \textbf{ERHTP\(_{53\%}\)}       & 93.65  & +0.23    & 54.2  & 2.18 \\ 
    \midrule
       MobileNet-V2     & 94.53  & -     & - & 1.00 \\
       \cdashline{1-5}
       DMC  \cite{Gao41}       & 94.49  & +0.26     & 40.0  & 1.67 \\
       SCOP  \cite{Tang14}     & 94.24  & -0.24   & 40.3  & 1.68 \\
       DDNP  \cite{Gao62}      & 94.81  & +0.23     & 43.0  & 1.75 \\
       ATO  \cite{Wu16}        & 94.78  & +0.33     & 45.8  & 1.84 \\
       \cdashline{1-5} 
       \noalign{\vspace{1.0pt}}   
       \rowcolor{gray!20}
       \textbf{ERHTP\(_{55\%}\)}      &   95.27  &   +0.74    &   54.7  & 2.20 \\
    \bottomrule
  \end{tabular}
  }
\end{table}

\subsection{CIFAR-100 Results}

For CIFAR-100, which is a fine-grained extension of CIFAR-10 with the same image count and resolution but 10$\times$ more classes. In Tab. \ref{tab2}, we use VGG-19 and ResNet-18 to verify the pruning performance of our method. For VGG-19, our method achieves a 6.06$\times$ speedup while reducing FLOPs by approximately the same as Kron-OBD, and attains a higher accuracy. Compared with pruning methods that require more careful design, such as EigenDamage and GReg, although our method has a loss in reducing FLOPs, it performs better and is simpler and more efficient (ERHTP -5.28\% vs. EigenDamage -8.16\%). In addition, we believe that adding FCE to the above method will achieve better results than the original approach. For ResNet-18, compared with two recent works OTOv2 and ATO, our algorithm prunes more FLOPs and enhance the performance of the pruned model. 

\begin{table}[!htbp]
  \renewcommand\arraystretch{1.5}
  \caption{Pruning performance on CIFAR-100 is summarized as follows, and + and - denoting a gain or loss relative to the baseline.}
  \label{tab2}
  \centering
  \resizebox{\columnwidth}{!}{%
  \begin{tabular}{l c c c c }
    \toprule
    Method & \makecell{Pruned Acc \\ (\%)} & \makecell{$\Delta$-Acc \\ (\%)} & \makecell{$\downarrow$ FLOPs \\ (\%)} & \makecell{Speedup \\ ($\times$)}\\
    \midrule
       VGG-19     & 73.62  & -     & - & 1.00 \\
       \cdashline{1-5} 
       NN Slimming \cite{Liu11}            & 58.69  & -14.65     & 77.6  & 4.46 \\
       Kron-OBD  \cite{Wang65}             & 60.70  & -12.64     & 82.6  & 5.75 \\
       EigenDamage  \cite{Wang65}          & 65.18  & -8.16     & 88.6  & 8.77 \\
       GReg  \cite{Wang66}                 & 67.75  & -6.27     & 88.7  & 8.85 \\
       \cdashline{1-5}
       \noalign{\vspace{1.0pt}}   
       \rowcolor{gray!20}
       \textbf{ERHTP\(_{84\%}\)}     & 68.34  & -5.28     & 83.5  & 6.06 \\ 
    \midrule
       ResNet-18     & 77.75  & -     & - & 1.00 \\
       \cdashline{1-5}
       OTOv2  \cite{Chen59}    & 74.96  & -       & 39.8  & 1.66 \\
       ATO  \cite{Wu16}     & 76.79  & -1.16   & 40.1  & 1.67 \\
       \cdashline{1-5} 
       \noalign{\vspace{1.0pt}}   
       \rowcolor{gray!20}
       \textbf{ERHTP\(_{46\%}\)}    &  78.81  &  +1.06    &  46.4  & 1.87 \\
    \bottomrule
  \end{tabular}
  }
\end{table}


\begin{table}[!htbp]
  \renewcommand\arraystretch{1.5}
  \caption{Pruning performance on ImageNet is summarized as follows, and + and - denoting a gain or loss relative to the baseline.}
  \label{tab3}
  \centering
  \resizebox{\columnwidth}{!}{%
  \begin{tabular}{l c c c c }
    \toprule
    Method & \makecell{Pruned Acc \\ (\%)} & \makecell{$\Delta$-Acc \\ (\%)} & \makecell{$\downarrow$ FLOPs \\ (\%)} & \makecell{Speedup \\ ($\times$)}\\
    \midrule
       ResNet-34     & 73.31  & -     & - & 1.00 \\
       \cdashline{1-5} 
       FPGM \cite{He12}           & 72.63  & -1.29     & 41.5  & 1.71 \\
       SCOP \cite{Tang14}           & 72.62  & -0.69     & 44.8  & 1.87 \\
       DMC  \cite{Gao41}           & 72.57  & -0.73     & 43.4  & 1.77 \\
       ATO \cite{Wu16}            & 72.92  & -0.39     & 44.1  & 1.79 \\
       \cdashline{1-5}
       \noalign{\vspace{1.0pt}}   
       \rowcolor{gray!20}
       \textbf{ERHTP\(_{44\%}\)}     & 72.96  & -0.35    & 43.9  & 1.78 \\ 
    \midrule
       ResNet-50     & 76.15  & -     & - & 1.00 \\
       \cdashline{1-5}
       LeanFlex-GKP \cite{Zhang69}   & 75.62  & -0.51     & 33.1  & 1.49 \\
       TMI-GKP \cite{Zhong70}        & 75.53  & -0.62     & 33.2  & 1.50 \\
       HRank  \cite{Lin13}             & 74.98  & -1.17     & 43.8  & 1.78 \\
       SCOP \cite{Tang14}                & 75.26  & -0.89     & 54.6  & 2.20 \\
       OCSPruner \cite{Ghimire63}      & 75.49  & -0.80     & 57.0  & 2.33 \\
       \cdashline{1-5} 
       \noalign{\vspace{1.0pt}}   
       \rowcolor{gray!20}
       \textbf{ERHTP\(_{47\%}\)}       & 76.17   & +0.02    & 47.0  & 1.88 \\ 
       \rowcolor{gray!20}
       \textbf{ERHTP\(_{56\%}\)}       &  75.92  & -0.23    & 55.8  & 2.26 \\
    \bottomrule
  \end{tabular}
  }
\end{table}

\subsection{ImageNet Results}

In pruning tasks, ImageNet serves as a large-scale benchmark that is more relevant to real applications and is also more sensitive to pruning. To evaluate the performance on mainstream visual models, we select the widely used ResNet-34/50 and DeiT-T/S as our test model in Tab. \ref{tab3}. For ResNet-34, our method achieves 1.78$\times$ speedup at 43.9\% FLOPs reduction, and the $\Delta$-Acc is the lowest. Compared to the recent ATO algorithm, we can improve 0.04\% accuracy after pruning under comparable FLOPs. For ResNet-50, which is a extended version of residual network, and is used as a common structure for visual tasks. In this model, we conduct two compression rate (47\% \& 56\%) to test our ERHTP's performance between sota models. Obviously, under 47\% pruning setting, our method can prune more FLOPs while improve the pruned model's  performance in terms of $\Delta$-Acc across LeanFlex-GKP, TMI-GKP and HRank. Similarly, our method also achieves best results among those in the 54\%–57\% compression range.

\section{Ablation Study}

\subsection{Ablation for Removal of Failure Channels}

As we mentioned above, nowadays pruning algorithms directly prune the original models, which calculate the importance of each channel at the same level by default. In Fig. \ref{fig1}, we have initiated preliminary discussions, and these channels actually exhibit three distinct characteristics. To further explore this issue, in Tab. \ref{tab4}, we conducted exhaustive tests on MobileNet-V2. We use the following simplified notation: \textbf{AZ}: All-Zero channels; \textbf{NZ}: Non-Zero channels, and \textbf{MX}: Mixed zero and non-zero channels.

\begin{table}[!htbp]
  \renewcommand\arraystretch{1.5}
  \caption{Ablation experiments on different types of channels.}
  \label{tab4}
  \centering
  \resizebox{\columnwidth}{!}{%
  \begin{tabular}{l c c c c c}
    \toprule
    \multirow{2}{*}{Method} & \multicolumn{3}{c}{Remove Strategy} & \multirow{2}{*}{Pruned Acc (\%)} & \multirow{2}{*}{$\Delta$-Acc (\%)} \\
    \cmidrule{2-4}
    & AZ & NZ & MX & & \\
    \midrule
     Baseline  & - & - & - & 94.53 & - \\
       \cdashline{1-6}
    \multirow{5}{*}{MobileNet-V2}
       & \checkmark &  &  & 95.13 & +0.60 \\
       &  & \checkmark &  & 94.90 & +0.37 \\
       &  &  & \checkmark & 10.00 & -84.53 \\
       & \checkmark & \checkmark &  & 94.88 & +0.35 \\
       &  & \checkmark & \checkmark & 10.00 & -84.53 \\
    \bottomrule
  \end{tabular}
  }
\end{table}

\begin{figure*}[t]
\centering
\includegraphics[width=1.0\textwidth]{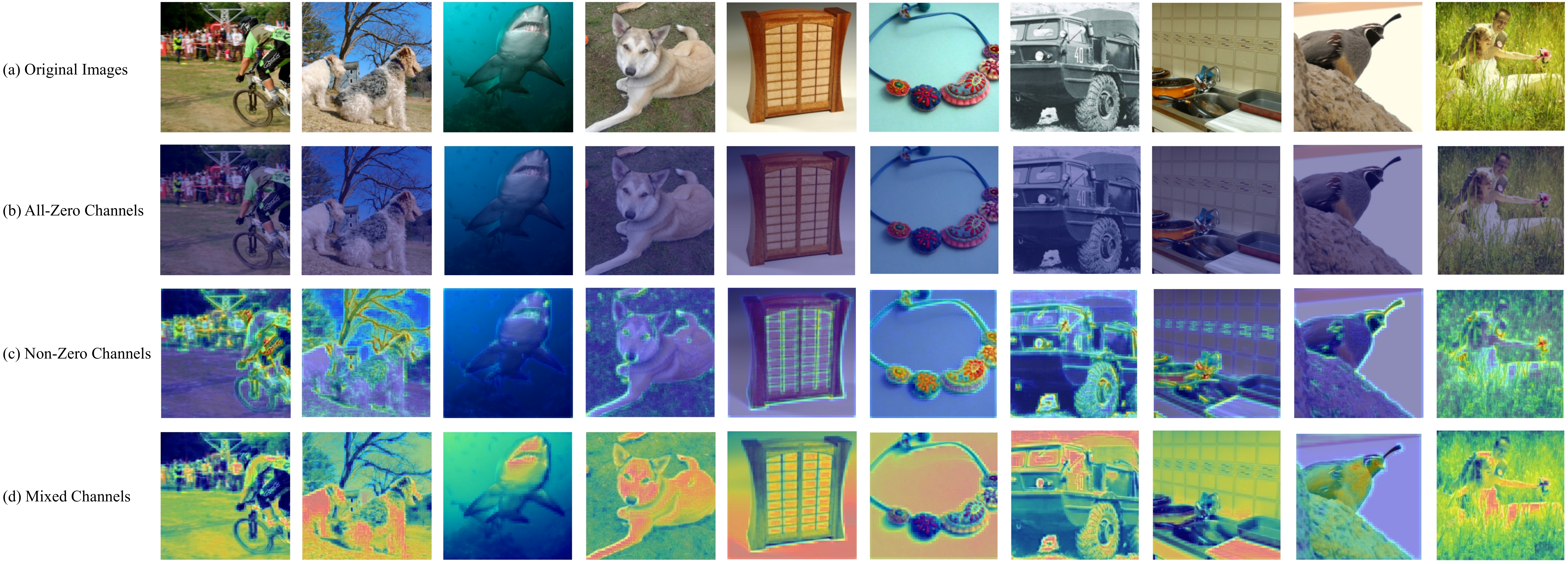}
\caption{Visualization of activation heatmaps for the three channel types based on 10 images randomly selected from ImageNet. (a) original images sampled from the dataset; (b) Channels that were not activated in any of the samples, meaning there are no regions of interest; (c) Activation channels that are non-zero in all samples, capturing low-frequency boundary information; (d) Channels that continuously change, focusing on local features strongly correlated with the input content.}
\label{fig5}
\end{figure*}

The experimental results in Tab. \ref{tab4} are consistent with our expectations, when the all-zero channel is removed, the accuracy of original model increases further. Because these channels occupy the original parameter space but do not participate in learning, they interfere with the updating of effective parameters. Additionally, when the key channels that continuously change during feature learning were removed, the accuracy naturally suffered a catastrophic drop. Surprisingly, we also observed that removing all channels that are non-zero across all samples does not degrade accuracy either. We assume these channels, which consistently remain non-zero, primarily learn low-frequency representations that are common across the entire image, including luminance, texture, and color. They do not encode local spatial details but act more like learnable biases with an overall linear variation. Furthermore, this linear elimination can be restored by the DNNs through their own fitting processes. In addition, we visualized the activation heatmap from an interpretable perspective, as shown in Fig. \ref{fig5}. Clearly, the visualization results are consistent with our analysis.

\subsection{Effect of FCE}
\begin{figure}[!htbp]
\centering
\includegraphics[width=\columnwidth]{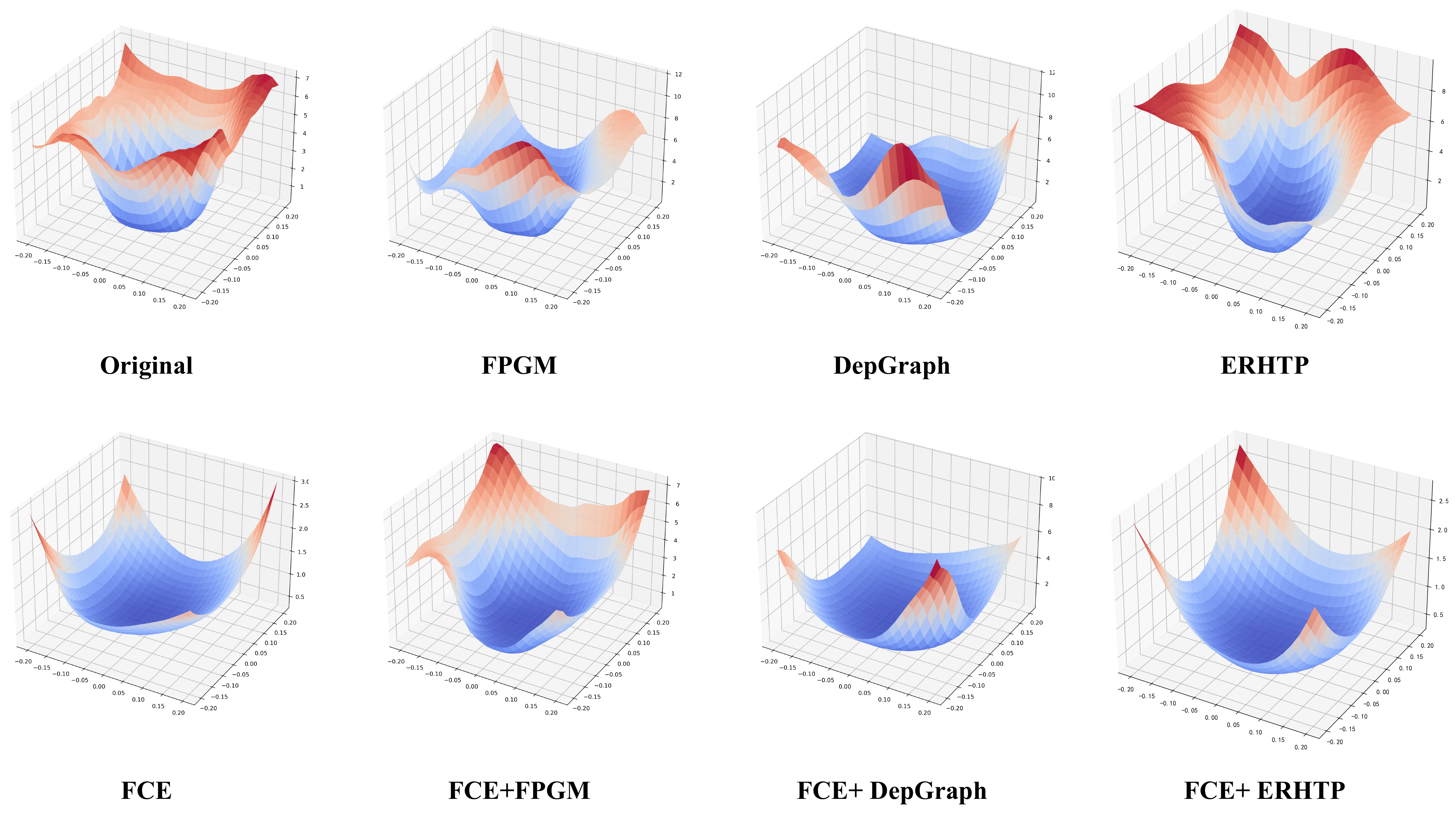}
\caption{Comparison of model loss landscape maps before and after applying FCE across different pruning methods.}
\label{fig9}
\end{figure}

After understanding the principles behind FCE, to investigate the specific changes its incorporation brings to pruned models, we selected our ERHTP model and two popular pruning methods \cite{He12, Fang76}, and conducted experiments using their official code. Specifically, unlike the accuracy metrics that have been discussed repeatedly in the past, we believe that removing these failure channels eliminates the noise and redundancy caused by model overfitting, thereby making the model more robust. In Fig. \ref{fig9}, we can find that pruning directly on the original model, whilst eliminating redundant channels, resulted in an extremely sharp cliff in the parameter space due to the abrupt removal of channels. Even a slight step in a random direction caused the loss to skyrocket. Although our ERHTP achieves a lower loss than other methods, it also has this issue. However, when FCE was introduced prior to pruning, the model was first reduced to a flat, wide basin, and thereafter, regardless of the splicing pruning used, this flat manifold was fully preserved, and the fine-tuned model converged further within this basin. These results further demonstrate that removing failed channels before pruning can effectively balance compression ratio and robust generalization ability.

\subsection{Effect of Our ERHTP Pruning}
To demonstrate the effectiveness of the sparsity allocation pruning method we proposed, which combines heavy-tailed self-regularization with shape and scale metrics, we conducted experiments on CIFAR-10 and ImageNet. Tab. \ref{tab8} shows the results, where w/o and w/ FCE denote the results obtained by applying ERHTP pruning directly to the original model without using the FCE and with FCE, respectively. We can see that without removing failure channel before pruning process, our method achieves results comparable to those of recent work at the similar FLOPs reduction. For example, compared with FPGM and HRank on ResNet-56, $\text{ERHTP}_\text{w/o FCE}$ improves accuracy by 0.20\% and 0.21\% (see Tab. \ref{tab5}). Similarly, on MobileNet-V2 and ResNet-50, our method achieved comparable results at the same compression rate. This demonstrates that, in addition to popular scale metrics, shape metrics can also be applied to pruning tasks, providing new insights for future research. In addition, after applying FCE prior to our ERHTP, without a doubt, the pruning performance on the three baseline models improved by 0.12\% to 0.48\%. Furthermore, for models with more failure channels, such as MobileNet-V2, pruning can reduce computational load even further while still improving performance. 

\begin{table}[!htbp]
  \renewcommand\arraystretch{1.5}
  \caption{Pruning results on ResNet-56 and MobileNet-V2 on CIFAR-10 and ResNet-50 on ImageNet are outlined below.}
  \label{tab5}
  \centering
  \resizebox{\columnwidth}{!}{%
  \begin{tabular}{l c c c c }
    \toprule
    Method & \makecell{Pruned Acc \\ (\%)} & \makecell{$\downarrow$ Params \\ (\%)} & \makecell{$\downarrow$ FLOPs \\ (\%)} & \makecell{Speedup \\ ($\times$)}\\
    \midrule
       ResNet-56     & 93.42  & -     & - & 1.00 \\
       \cdashline{1-5}
       FPGM  \cite{He12}              & 93.49  & -0.10     & 52.6  & 2.11 \\
       HRank  \cite{Lin13}             & 93.17  & -0.09     & 50.0  & 2.00 \\
       \cdashline{1-5} 
       \noalign{\vspace{1.0pt}}   
       \rowcolor{gray!20}
       \textbf{ERHTP~\(_{\text{w/o FCE}}\)}       & 93.53  & +0.11  & 52.1  & 2.09 \\ 
       \rowcolor{gray!20}
       \textbf{ERHTP~\(_{\text{w/ FCE}}\)}       & 93.65  & +0.23  & 54.2  & 2.18 \\ 
    \midrule
       MobileNet-V2     & 94.53  & -     & - & 1.00 \\
       \cdashline{1-5}
       SCOP  \cite{Tang14}      & 94.24  & -0.24     & 40.3  & 1.68 \\
       DMC  \cite{Gao41}        & 94.49  & +0.26     & 40.0  & 1.67 \\
       \cdashline{1-5} 
       \noalign{\vspace{1.0pt}}   
       \rowcolor{gray!20}
       \textbf{ERHTP~\(_{\text{w/o FCE}}\)}      &   94.79  &   +0.26    &  43.2  & 1.76 \\
       \rowcolor{gray!20}
       \textbf{ERHTP~\(_{\text{w/ FCE}}\)}       & 95.27  & +0.74  & 54.7  & 2.20 \\ 
    \midrule
       ResNet-50     & 76.15  & -     & - & 1.00 \\
       \cdashline{1-5}
       SCOP  \cite{Tang14}        & 75.26  & -0.89     & 54.6  & 2.20 \\
       OCSPruner  \cite{Ghimire63}   & 75.49  & -0.80     & 57.0  & 2.33 \\
       \cdashline{1-5} 
       \noalign{\vspace{1.0pt}}   
       \rowcolor{gray!20}
       \textbf{ERHTP~\(_{\text{w/o FCE}}\)}      &   75.52  &   -0.63    &  55.7  & 2.26 \\
       \rowcolor{gray!20}
       \textbf{ERHTP~\(_{\text{w/ FCE}}\)}       & 75.92  & -0.23  & 55.8  & 2.26 \\ 
    \bottomrule
  \end{tabular}
  }
\end{table}

\vspace*{-8pt}
\section{Conclusion}
\label{sec:conclusion}
In this paper, we designed a novel Failure Channel Exclusion (FCE) strategy by monitoring the activation outputs of each layer to improve the performance of network pruning methods. Based on this strategy, we proposed an effective pruning framework suitable for a variety of visual models, including CNNs and ViTs. Meanwhile, we presented an ERHTP method based on the heavy-tailed self-regularization theory. Without exception, our ERHTP method can also improve its performance by using our FCE strategy. Experimental results on various mainstream benchmark datasets 
and models show that our method consistently performs 
better than previous pruning methods.
\section*{LLM Usage Statement}
\label{sec: llmusage}

No LLM or AI-assisted tools were used in this paper. All content, figures, tables, and analyses in this paper are our original work.

{
    \small
    \bibliographystyle{ieeenat_fullname}
    \bibliography{main}
}


\clearpage
\setcounter{page}{1}
\maketitlesupplementary

\section{Related Works}
\label{sec:related}

\subsection{Unstructured Weight Pruning}

Unstructured weight pruning generates sparse matrices by removing insignificant elements from the weight matrix, allowing the network to produce sparse patterns at arbitrary locations. Early research stemmed from the Optimal Brain Damage (OBD) \cite{LeCun32} and the Optimal Brain Surgeon (OBS) \cite{Hassibi33} methods. These works rely on second-order Hessian information to assess weight importance and iteratively prune the parts with the least impact on the loss. Subsequently, Han \etal \cite{Han10} proposed a learning weight connection scheme that established the three-stage \textit{training–pruning–fine-tuning} paradigm, achieving effective compression of DNNs. Furthermore, Morcos \etal \cite{Morcos36}, under the lottery ticket hypothesis \cite{Frankle19}, analyzed the distribution of winning lottery tickets and proposed that winning ticket initialization is not limited to specific datasets or optimizers but exhibits transferability across datasets and optimizers. Liu \etal \cite{Liu20} pointed out that the true value of pruning lies in the network architectures it discovers, rather than in the retained weights, and noted that under certain models, the Lottery Hypothesis actually performs worse than random initialization. Although weight pruning can significantly reduce the number of model parameters, without the support of sparse computation libraries or specialized hardware, it is difficult to truly reduce storage and computational overhead.

\subsection{Structured Pruning}

Structured pruning attempts to eliminate structured components in a DNNs, such as kernels, channels, blocks, layers, and so on. Unlike unstructured weight pruning, structured pruning results in more regular sub-networks, which are more hardware-friendly. However, as suggested by the ``\textit{no free lunch}'', removing an entire block leads to an accuracy gap that is harder to compensate for than removing weights in a fine-grained manner. Filter pruning attempts to remove the filters which feature extraction capabilities can be replaced by other filters without affecting accuracy \cite{Li39}. For channel pruning, Gao \etal propose a series of works \cite{Gao41, Gao15, Wu16, Gao24} in which they treated the entire channel pruning process as a differentiable optimization problem by relaxing the discrete binary structured gates to continuous values $g \in [0,1]$.  For pruning layers, Yu \etal \cite{Yu17} insert several shallow classifiers into the class token of the intermediate layers of transformers and select one shallow classifier as the output and discarded all subsequent blocks, thereby training a more compact model in a single pass. Furturemore, Su \etal \cite{Su18} point out that the true reason for layer pruning failure is not overly coarse granularity, but rather the failure to account for heterogeneity across layers. Therefore, they designed a model accuracy predictor to determine the sparsity rate of different layers, and they remove activation functions between two linear layers and directly merge the adjacent layers avoiding dimensional mismatch.

\subsection{Heavy-Tailed Self-Regularization Theory}

HT-SR theory \cite{Martin29, Martin30} reveals, based on implicit phenomena arising from the training process of modern DNNs, that for well-trained neural network layers, the ESDs are typically heavy-tailed due to the strong correlation among the weight matrices. Furthermore, the more pronounced the heavy-tailed nature, the higher the training quality of the current layer and the stronger its generalization ability \cite{Martin46}. The HT-SR theory requires no training data and has already been widely applied in various machine learning scenarios. For example, layer quality metrics can be used to diagnose potential internal issues in a specific model and provide an optimal strategy for adjusting the learning rate on a layer-wise basis \cite{Zhou28}. Similarly, He \etal \cite{He27} argue that weight decay during training should also be tied to layer quality, particularly during the training process of LLMs. Lu \etal \cite{Lu25} use it in LLM unstructured weight pruning to assign pruning rates based on differences in layer quality and systematically compared the effectiveness of shape metrics and scale metrics. To the best of our knowledge, the application of HT-SR theory to structured pruning of visual models has received limited attention. Most existing structured pruning methods are either data-driven or rely entirely on data-free static magnitude comparisons. However, layer quality embodies task specific knowledge and is naturally and efficiently suited for structured pruning.

\section{Experimental setup} \label{app1}

\subsection{Dataset}

\noindent \textbf{CIFAR-10 \cite{Krizhevsky55}.} The CIFAR-10 dataset consists of 60,000 color images at a resolution of 32$\times$32 pixels, evenly distributed across 10 mutually exclusive classes, including airplane, automobile, bird, cat, deer, dog, frog, horse, ship, and truck, with 6,000 images per class. The dataset is split into 50,000 training images and 10,000 test images, which has long served as the standard benchmark for small-scale image classification.

\noindent \textbf{CIFAR-100 \cite{Krizhevsky55}.} CIFAR-100 shares the same image scale and resolution as CIFAR-10  but extends the label space to 100 classes, each containing 600 images, where 500 for training and 100 for testing. A distinctive feature of CIFAR-100 is its hierarchical label structure, which makes CIFAR-100 suitable not only for fine-grained classification evaluation but also for hierarchical classification and multi-task learning areas.

\noindent \textbf{ImageNet \cite{Deng56}.} ImageNet is a large-scale image dataset, in which each synset corresponds to a visual concept and is illustrated by an average of approximately 500 to 1,000 human-annotated images. In this paper, we focus primarily on research in image classification, the ILSVRC ImageNet Large Scale Visual Recognition Challenge (ILSVRC) subset is adopted, comprising 1,000 categories with approximately 1.2 million training images and 50,000 validation images, which are preprocessed to 224$\times$224 to suit mainstream network architectures. The scale and hierarchical organization of ImageNet have established it as a critical benchmark for assessing the generalization capability of deep models.

\subsection{Evaluation Metrics}

\noindent \textbf{Acc.} Let $N$ denote the total number of samples in the evaluation set. To comprehensively evaluate the model's performance, we report Top-1 classification accuracy. 

Top-1 accuracy requires the predicted class with the highest probability to match the ground-truth label. Let $N_{\text{Top-1~correct}}$ be the number of correctly classified samples under this criterion. The Top-1 classification accuracy is defined as:

\begin{equation}
A_{\text{Top-1}} = \frac{N_{\text{Top-1 correct}}}{N} \times 100\%.
\end{equation}

Furturemore, we set $A_{\text{Base}}$ as the accuracy of the original model, and $A_{\text{Pruned}}$ as the accuracy after pruning. Then, the accuracy gap between them is defined as:

\begin{equation}
\Delta\text{-}Acc = A_{\text{Pruned}} - A_{\text{Base}}.
\end{equation}

\noindent \textbf{Model Size.} Let a network with $L$ layers, We use number of parameters (Params) and floating-point operations (FLOPs) to denote the model size, and after pruning the amount of decrease of them can be defined as:

\begin{equation}
\downarrow \text{Params} = \frac{\text{Params}_{\text{Base}} - \text{Params}_{\text{Pruned}}}{\text{Params}_{\text{Base}}} \times 100\%.
\end{equation}

\begin{equation}
\downarrow \text{FLOPs} = \frac{\text{FLOPs}_{\text{Base}} - \text{FLOPs}_{\text{Pruned}}}{\text{FLOPs}_{\text{Base}}} \times 100\%.
\end{equation}

\noindent \textbf{Speedup.} In practice, FLOPs are often calculated as twice the number of multiply-accumulate operations (MACs), as one MAC consists of one multiplication and one addition. We report MACs as the standard metric for computational complexity. Based on this, we define the Speedup of our method over the baseline as the ratio of their MACs. Then, the Speedup is defined as:

\begin{equation}
\text{Speedup} = \frac{\text{MACs}_{\text{Base}}}{\text{MACs}_{\text{Pruned}}}.
\end{equation}

A Speedup value greater than 1$\times$ indicates that model requires fewer computational operations and is therefore more efficient than the baseline.

\noindent \textbf{Throughput.}Throughput represents the number of samples a model can process per unit of time (imgs/s) and reflects the actual inference speed of model under a fixed hardware and software environment. Formally, let $N_{\text{batch}}$ denote the batch size and $T_{\text{batch}}$ denote the average inference time for processing one batch. The throughput is calculated as:

\begin{equation}
\text{Throughput} = \frac{N_{\text{batch}}}{T_{\text{batch}}}.
\end{equation}

\noindent \textbf{Latency.} Latency measures end-to-end response time, which is critical for real-time deployments. We define latency as the average time it takes for the model to process a single image. The latency is calculated as:

\begin{equation}
\text{Latency} = \frac{T_{\text{batch}}}{N_{\text{batch}}}.
\end{equation}

Note that in the actual test, we set the batch size to 1, so the latency is equal to $T_1$.

\begin{algorithm}
\caption{Failure Channel Exclusion is All Network Pruning Methods Need}
\begin{algorithmic}[1]\label{alg1}
\STATE \textbf{Input:} Pre-trained model $\mathcal{M}$ with $L$ layers, validation set $\mathcal{D}_{val}$.

\textbf{/* Failure Channel Exclusion. */}

\FOR{layer $l$ from 1 to $L$}
    \STATE Classify each channel into all-zero, non-zero, or mixed by collecting layer-wise outputs $A_{l,n}^{i}$ on $\mathcal{D}_{val}$.
    \STATE Mark failure channels $F_{l}^{i}$ if $A_{l,n}^{i}=0$ for all $n$. 
\ENDFOR
\STATE Remove failure channels from $\mathcal{M}$ to obtain $\mathcal{M}'$.

\textbf{/* Model Pruning. */}

\STATE Using pruning metric on $\mathcal{M}'$.

\RETURN Pruned model $\mathcal{M}^{*}$, then fine-tune it.

\end{algorithmic}
\end{algorithm}

\begin{algorithm}
\caption{Effective-Rank Heavy-Tail Pruning}
\begin{algorithmic}[1]\label{alg2}
\STATE \textbf{Input:} Pre-trained model $\mathcal{M}$ with $L$ layers, sparsity range $[s_1, s_2]$, calibration strength $\epsilon$.

\FOR{layer $l$ from 1 to $L$}
    \STATE Compute ESD of $X_l = W_l^{\top} W_l$ and fit power law.
    \STATE Estimate $\mathrm{PL\_Alpha\_Hill}$ via Hill estimator. 
\ENDFOR
\STATE Sort layers by $\alpha$ and group into $K$ contiguous intervals.
\FOR{each group $I_t$}
    \STATE Normalize $\log \lambda_{i,\max}$ within $I_t$ to get $\tilde{\lambda}_{i}$.
    \STATE Calibrate $\alpha_{i}^{\mathrm{adj}} = \hat{\alpha}_{i} - \epsilon R_t(\tilde{\lambda}_{i} - \frac{1}{2})$. 
\ENDFOR
\STATE Map calibrated exponents to sparsity $s_l$. 
\FOR{layer $l$ from 1 to $L$}
    \STATE Compute channel correlation matrix $R$ and effective rank $\mathrm{erank}(R)$. 
    \STATE Select cluster center $c^{*}$. 
    \STATE Keep $c^{*}$ and Top-$K$ remaining channels.
\ENDFOR
\RETURN Pruned model $\mathcal{M}^{*}$.
\end{algorithmic}
\end{algorithm}

\section{Our FCE and ERHTP Algorithm}

The FCE and ERHTP have been discussed above, respectively. As summarized in Alg. \ref{alg1} and Alg. \ref{alg2}, we consolidate them into two complete procedure. The Alg. \ref{alg1} takes as input a pre-trained visual model $\mathcal{M}$ comprising $L$ layers; the validation set $\mathcal{D}_{val}$, used for collecting activation output statistics; \textbf{(lines 2–5)} implements Failure Channel Exclusion (FCE). For each layer, we randomly sample 4,000 images in dataset as the $\mathcal{D}_{val}$, and channel activations  $A_{l,n}^{i}$ are gathered over $\mathcal{D}_{val}$ and categorized as all-zero, non-zero, or mixed (zero/non-zero alternation). Channels whose responses remain zero across all samples are identified as failure channels. These units are removed directly, after which a brief fine-tuning yields the intermediate model $\mathcal{M}'$. Then, based on the $\mathcal{M}'$, existing pruning methods can be applied flexibly (i.e., magnitude-based, feature map-based, gated-based or optimization-based). Ultimately, we can obtain a more robust and generalizable pruned subnetwork, which yields better results than pruning the original model when fine-tuned. 

From the perspective of combining shape metrics and scale metrics, we propose a pruning method for ERHTP, as shown in Alg. \ref{alg2}. The algorithm takes as input a pre-trained visual model $\mathcal{M}$ comprising $L$ layers; the range of layer-wise sparsity $s_1,s_2$; and the $\epsilon$ hyperparameter governing the strength of scale calibration. For each layer, the empirical spectral density of the correlation matrix is computed and a power-law exponent, PL\_Alpha\_Hill, is fitted via the Hill estimator as a shape metric of layer training quality. Since this metric tends to be locally homogeneous in visual models, layers are first sorted by $\alpha$ and partitioned into $K$ contiguous intervals. Within each interval, the normalized maximum singular value $\tilde{\lambda}_{i}$ is employed to refine the exponent into $\alpha_{i}^{\mathrm{adj}}$, which is then linearly mapped to a layer-wise sparsity $s_l$ to satisfy the global budget. For structured pruning, the algorithm departs from magnitude-only comparison and instead adopts a correlation-oriented view. The channel correlation matrix and its effective rank are calculated to quantify structural redundancy; subsequently, the channel with the highest average internal correlation is chosen as the cluster center $c^*$. Cluster centers are retained first, and the remaining channels are ranked by Slimming Pruner, with the Top-K portion kept according to $s_l$. The resulting model $\mathcal{M}^{*}$ is finally fine-tuned to recover performance.

As expected, the conclusions from the experimental section have shown that our ERHTP, when combined with FCE, can also achieve better results. Unlike existing structured pruning methods that employ a uniform pruning rate and rely on heuristic design, ERHTP allocates a sparsity budget across layers based on training quality and performs structured pruning. Meanwhile, the FCE framework ensures that the pruning algorithm operates in a flat environment while balancing extreme compression rates with robust generalization capabilities. Finally, these design choices collectively ensure that the compressed subnetworks can be fairly compared structurally, without leaving any significant redundancy.

\begin{table}[!htbp]
  \renewcommand\arraystretch{1.5}
  \caption{Pruning performance on CIFAR-10 is summarized as follows, and + and - denoting a gain or loss relative to the baseline.}
  \label{tab6}
  \centering
  \resizebox{\columnwidth}{!}{%
  \begin{tabular}{l c c c c }
    \toprule
    Method & \makecell{Pruned Acc \\ (\%)} & \makecell{$\Delta$-Acc \\ (\%)} & \makecell{$\downarrow$ FLOPs \\ (\%)} & \makecell{Speedup \\ ($\times$)}\\
    \midrule
       ViT-S     & 87.95  & -     & - & 1.00 \\
       \cdashline{1-5}
       $L_1$-norm    & 86.83  & -1.12   &   46.6  & 1.87 \\
       Iso-Prune \cite{Fang64}   & 86.99  & -0.96   &   50.0  & 2.00 \\
       \cdashline{1-5}
       \noalign{\vspace{1.0pt}}   
       \rowcolor{gray!20}
       \textbf{ERHTP\(_{50\%}\)}      &   88.15  &   +0.20    &   49.9  & 2.00 \\
       \rowcolor{gray!20}
       \textbf{ERHTP\(_{60\%}\)}      &   87.52  &   -0.43   &   60.1  & 2.50 \\
    \midrule
       DeiT-T     & 72.20  & -     & - & 1.00 \\
       \cdashline{1-5}
       SSP \cite{Chen73}           & 68.59  & -3.61   &   23.7  & 1.31 \\
       S\textsuperscript{2}ViTE \cite{Chen73}        & 70.12  & -2.08   &   23.7  & 1.31 \\
       HVT \cite{Pan74}           & 69.70  & -2.50   &   46.2  & 1.86 \\
       WDPruning \cite{Yu17}     & 70.34  & -1.86   &   46.2  & 1.86 \\
       \cdashline{1-5}
       \noalign{\vspace{1.0pt}}   
       \rowcolor{gray!20}
       \textbf{ERHTP\(_{49\%}\)}      &   70.91  &   -1.29    &   48.7  & 1.95 \\
    \midrule
       DeiT-S     & 79.85  & -     & - & 1.00 \\
       \cdashline{1-5}
       SSP  \cite{Chen73}          & 77.74  & -2.11   &   31.6  & 1.46 \\
       S\textsuperscript{2}ViTE  \cite{Chen73}       & 79.22  & -0.63   &   31.6  & 1.46 \\
       HVT \cite{Pan74}            & 78.00  & -1.85   &   47.8  & 1.92 \\
       WDPruning \cite{Yu17}      & 78.38  & -1.47   &   43.5  & 1.77 \\
       \cdashline{1-5}
       \noalign{\vspace{1.0pt}}   
       \rowcolor{gray!20}
       \textbf{ERHTP\(_{33\%}\)}      &   79.31  &   -0.54    &  33.1  & 1.49 \\
       \rowcolor{gray!20}
       \textbf{ERHTP\(_{50\%}\)}      &   78.20  &   -1.65    &  49.9  & 2.00 \\

    \bottomrule
  \end{tabular}
  }
\end{table}

\begin{table}[!htbp]
  \renewcommand\arraystretch{1.5}
  \caption{Statistics on Channel Activation Outputs of CNN-Based and ViT-Based Visual Models.}
  \label{tab7}
  \centering
  \resizebox{\columnwidth}{!}{%
  \begin{tabular}{l c c  c c c c}
    \toprule
    Method & Dataset & All-Zero & Non-Zero & Mixed & Total \\
    \midrule
      VGG-19 & CIFAR-100 & 1337 & 0  & 12359   & 13696  \\
    \midrule
      MobileNet-V2 & CIFAR-10  & 5056 & 869  & 9659   & 15584  \\
    \midrule
      ResNet-18 & CIFAR-10 & 72 & 4  & 3828   & 3904  \\
    \midrule
      ResNet-56 & CIFAR-10  & 159 & 27  & 1846   & 2032  \\
    \midrule
      ResNet-50 & ImageNet  & 203 & 156  & 22361  & 22720  \\
    \midrule
      DeiT-T & ImageNet  & 94 & 1  & 9121   & 9216  \\
    \midrule
      DeiT-S & ImageNet   & 1924 & 38  & 16470   & 18432  \\
    \bottomrule
  \end{tabular}
 }
\end{table}

\begin{table}[!htbp]
  \renewcommand\arraystretch{1.5}
  \caption{Distribution of the number of failure channels on DeiTs.}
  \label{tab8}
  \centering
  \resizebox{\columnwidth}{!}{%
  \begin{tabular}{l c c c c c c c c c c c c}
    \toprule
    \multirow{2.5}{*}{Method} & \multicolumn{12}{c}{Layer index} \\
    \cmidrule(lr){2-13}
    & 1  & 2 & 3 & 4 & 5 & 6 & 7 & 8 & 9 & 10 & 11 & 12\\
    \midrule
    DeiT-T & 1  & 0 & 0 & 0 & 0 & 1 & 0 & 4 & 65 & 19 & 3 & 1 \\
    \midrule
    DeiT-S & 4  & 2 & 0 & 1 & 1 & 4 & 42 & 593 & 698 & 468 & 108 & 3 \\
    \bottomrule
  \end{tabular}
 }
\end{table}

\section{Pruning results on ViT and DeiTs Models}

Unlike CNNs, the ViT model focuses on global interaction and requires more refined pruning design. For ViT-S, our method prunes the same level FLOPs while achieves the best $\Delta$-Acc. We show the specific comparison experiment results in Tab. \ref{tab6}. For example, when we remove 10.1\% more FLOPs than Iso-Prune, we can still obtain less accuracy gap. For the popular DeiT model, we choose its tiny and small version between the recent structured pruning methods, including SSP, S\textsuperscript{2}ViTE, HVT, and WDPruning. For DeiT-T, our method prunes more FLOPs and achieves a speedup of 1.95$\times$, while improving accuracy by 0.57\% to 2.32\%. For DeiT-S, our method outperforms the aforementioned comparison models under two different sparsity ratios. At a sparsity rate of 33\%, our method reduces FLOPs more than SSP and S\textsuperscript{2}ViTE, while improving accuracy by 1.57\% and 0.09\%, respectively. Similarly, at a sparsity rate of 50\%, our method also achieves the best results, with a 49.9\% reduction in FLOPs and $\Delta$-Acc metric of -1.65\%.

\begin{figure*}[htbp]
\centering
\includegraphics[width=1.0\textwidth]{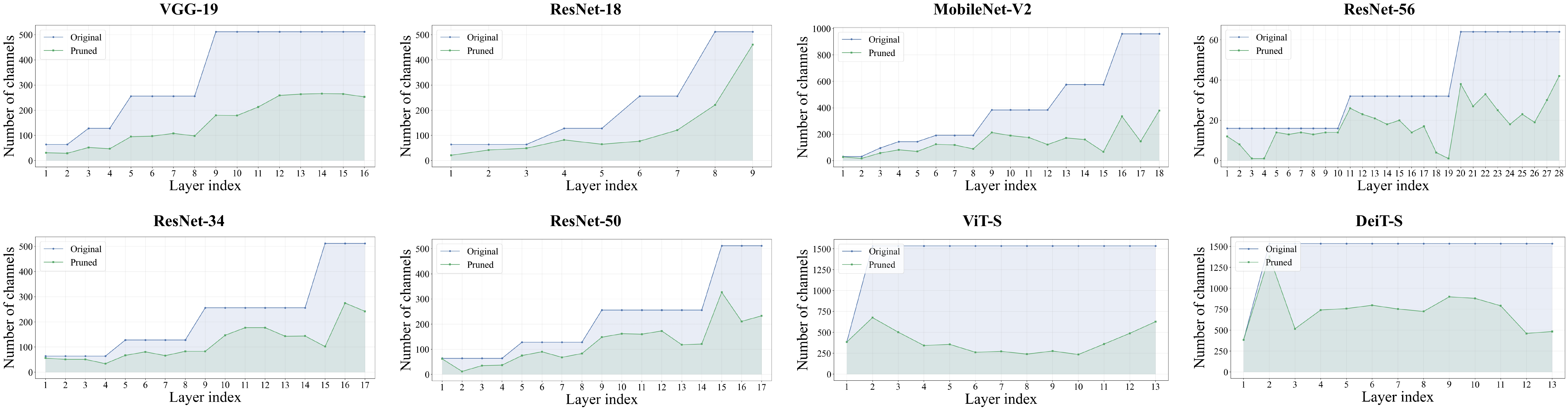}
\caption{The distribution of layer-wise sparsity rates for each visual models, with the target sparsity range centered around 0.5.}
\label{fig7}
\end{figure*}

\begin{figure*}[htbp]
\centering
\includegraphics[width=1.0\textwidth]{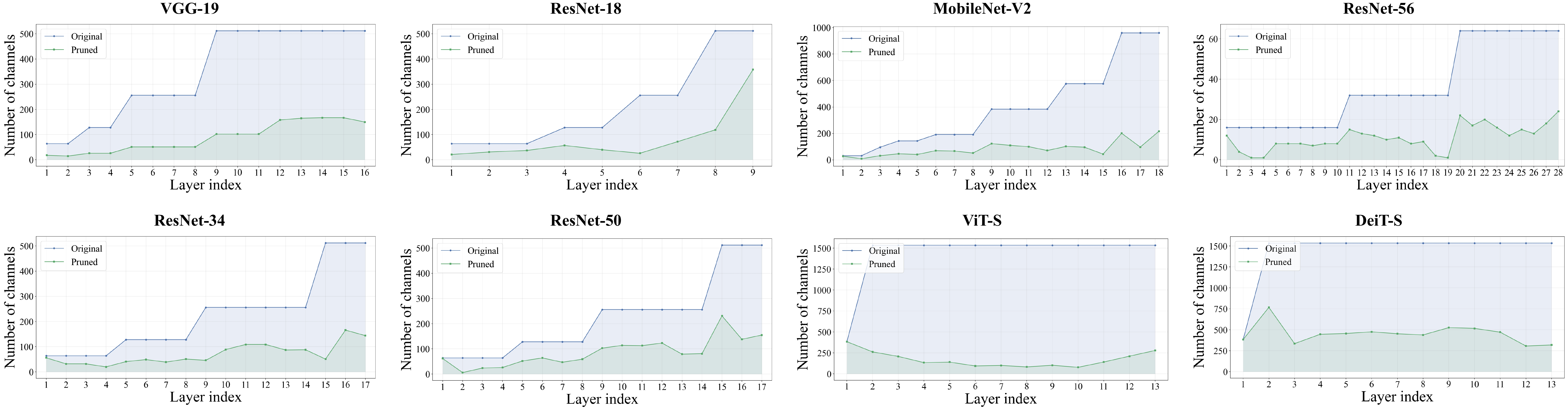}
\caption{The distribution of layer-wise sparsity rates for each visual models, with the target sparsity range centered around 0.8.}
\label{fig8}
\end{figure*}

\section{Statistical Analysis of Channel Activation} 

To conduct a more detailed analysis of the phenomenon where channel activation outputs exhibit different specific behaviors in current visual models, we performed a detailed analysis of mainstream models such as VGG-19, MobileNet-V2, ResNet-18/56/50, and DeiT-T/S/B. The results are shown in Tab. \ref{tab7}. For CNN-based models, the $\text{ReLU (.)}$ is commonly used in activation function, which can be analyzed simply by counting the two types of cases among the samples (zero activation and positive activation). However, when we shift our focus to ViT-based models, the discussion becomes slightly more complex because the activation function has been replaced with $\text{GELU (.)}$, which is a variant of $\text{ReLU (.)}$. The definitions of the two activation functions are as follows:

\begin{equation}
\text{ReLU}(x) = \max(0, x) = 
\begin{cases} 
x, & \text{if } x > 0 \\
0, & \text{if } x \le 0
\end{cases}
\end{equation}

\begin{equation}
\text{GELU}(x) = x \cdot \Phi(x),
\end{equation}

\noindent where $\text{GELU (.)}$ is a fully differentiable function, and $\Phi(x)$ is a smooth soft thresholding function (probabilistic weights) that behaves similarly to $\text{ReLU (.)}$, preserving the entire input signal when $x$ is a very large positive number and clipping the input signal when $x$ is a very large negative number. However, when $x$ is a small negative number, $\text{GELU (.)}$ allows a small amount of negative information to pass through. Given the differences between the two activation functions, a simple transfer approach may not work for all models. Thus, in practice, for $\text{GELU (.)}$ we classify both constant positive and constant negative channels into the non-zero category and set a threshold of $\tau$ = $10^{-6}$; if the activation output $A_{l,n}^{i}<\tau$, the channel is deemed to be failure.

In Tab. \ref{tab7}, we can find that the number of failure channels is influenced by the network depth and width. For example, a 56-layer ResNet has more failure channels (redundancy) than an 18-layer ResNet on the same CIFAR-10 dataset. Moreover, when the depth is similar, a wider architecture results in more failed channels, including ResNet-56 vs. ResNet-50 and the DeiTs series.

Furturemore, we show the details of faliure channels of visual models in Tab. \ref{tab8}. Due to the limited depth of the table, we use the DeiTs series of models as an example. It is clear that most of the failure channels are concentrated in the deeper regions, particularly in the section where the depth is greater than 8. This is consistent with the layer-wise pruning rate of the DeiT model mentioned in recent pruning works, and is also related to the disappearance of deep information discussed. Therefore, to prevent the assessment of pruning importance from being disrupted by these failure channels, it is crucial to remove them, especially in key pruning regions. 

\begin{table}[!htbp]
  \renewcommand\arraystretch{1.5}
  \caption{Aablation experiments of $\lambda_{max}$ on ResNet-18/56 with different sparsity rates on CIFAR-10.}
  \label{tab9}
  \centering
  \resizebox{\columnwidth}{!}{%
  \begin{tabular}{l c c c c}
    \toprule
    Method & Sparsity Rate & Remove  (\%) & Pruned Acc (\%) \\
    \midrule
    \multirow{4}{*}{\makecell{ResNet-18 \\ (Base: 94.36\%)}} 
    & \multirow{2}{*}{0.5}
       & + $\lambda_{max}$ & 95.07   \\
       & & w/o $\lambda_{max}$  & 94.83   \\
    \cdashline{2-5}
    & \multirow{2}{*}{0.7}
       & + $\lambda_{max}$ & 94.62   \\
       & &w/o $\lambda_{max}$  & 94.32   \\
    \hline
    \multirow{4}{*}{\makecell{ResNet-56 \\ (Base: 93.42\%)}} 
    & \multirow{2}{*}{0.3}
       & + $\lambda_{max}$ & 93.71   \\
       & & w/o $\lambda_{max}$  & 93.49   \\
    \cdashline{2-5}
    & \multirow{2}{*}{0.5}
       & + $\lambda_{max}$ & 93.65   \\
       & & w/o $\lambda_{max}$  & 93.28   \\
    \bottomrule
  \end{tabular}
  }
\end{table}

\section{The Effect of the Local Sparsity Rate Adjustment.}

To verify the issue of uniform local sparsity distribution resulting from the global sparsity distribution guided by the original heavy-tailed index, we performed an ablation study on $\lambda_{max}$. Tab. \ref{tab9} presents the results among ResNet-18 and ResNet-56, where w/o $\lambda_{max}$ represents using the standard PL\_Alpha\_Hill to allocate sparsity and + $\lambda_{max}$ is our method. Although using PL\_Alpha\_Hill directly to guide visual model pruning can improve accuracy in some cases, our method consistently outperforms it as the sparsity increases. For example, under 0.7 sparsity rate, our method improved accuracy by 0.26\%, while the comparison method reduced accuracy by 0.04\% on ResNet-18. Similarly, our method improved the top-1 accuracy by 0.37\% at a sparsity rate of 0.5 on Reset-56. Therefore, making the sparsity rates adjustment can effectively improve the accuracy of the pruned model. These results also inspire us to consider that combining shape metrics and scale metrics may be an effective approach for future research on pruning methods.

\section{Visualization of Sparsity}

As shown in Fig. \ref{fig7} and Fig. \ref{fig8}, to more clearly illustrate the distribution of layers-wise sparsity in the subnetworks obtained using our method, we visualized various visual models at two sparsity levels of 0.5 and 0.8. Clearly, because our method allocates sparsity based on the quality of the pre-trained model while performing fine-grained adjustments locally, it assigns pruning rates differentially layer by layer across various methods. Specifically, we assign a lower sparsity rate to layers with high training quality, and conversely, a higher sparsity rate to layers with poor training quality. For example, we assign a lower sparsity rate to the shallow layers of VGG-19 and ResNet-18 because these layers are used to extract key feature information, while we assign a higher sparsity rate to the deeper layers. For deep and redundant models such as ResNet-56 and MobileNet-V2, our sparsity assignment is more flexible. In particular, for certain layers, we can even assign a sparsity rate of approximately 90\%. Furturemore, in Fig. \ref{fig8}, we can find that as the sparsity rate increases, the overall layer-wise sparsity rate decreases. However, it is clear that the pruned sub-networks also follow the same trend layer by layer. Thus, our method can minimize the performance gap between the pruned model and the original model by maintaining the training quality based on the pre-trained model as the sparsity rate increases.

\section{Comparison with Uniform Pruning}

\begin{figure}[htbp]
\centering
\includegraphics[width=\columnwidth]{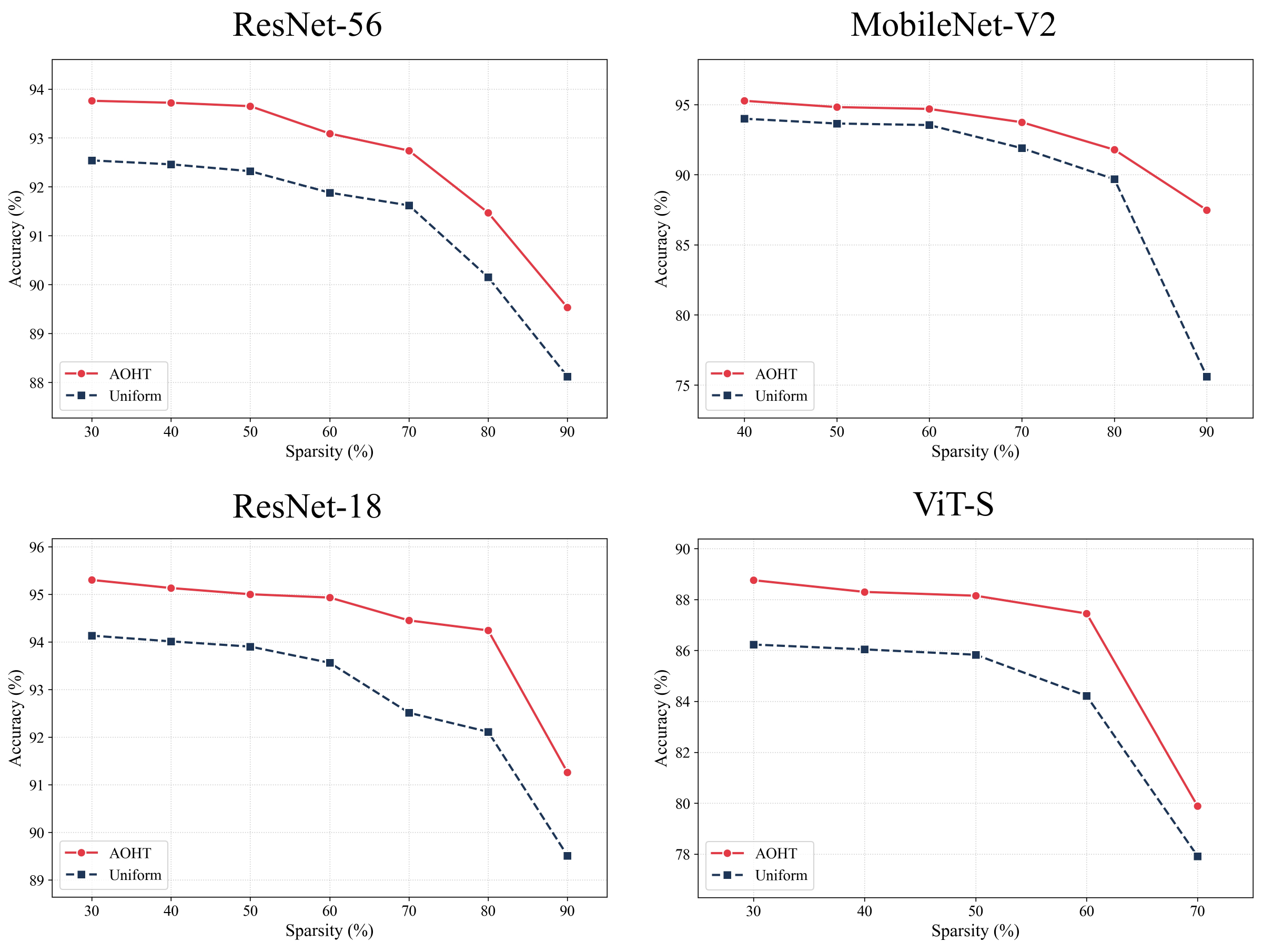}
\caption{Comparative experiments of ERHTP and uniform pruning at different sparsity rates with ResNet-56, MobileNet-V2, ResNet-18, and ViT-S.}
\label{fig6}
\end{figure}

Our method can adaptively provide a globally non-uniform sparsity distribution based on the training quality of the pre-trained model and can be effectively adapted to various existing visual models. To compare with traditional uniform pruning methods, we selected four commonly used vision models, including ResNet-56, MobileNet-V2, ResNet-18, and ViT-S. The results are shown in Fig. \ref{fig6}. Notably, our method outperforms the uniform pruning method across all sparsity levels. In particular, even at high sparsity levels, our method is able to maintain accuracy better than a uniform strategy because it continues to make feasible allocations based on training quality as the pruning rate increases.

\begin{table*}[!htbp]
  \renewcommand\arraystretch{1.5}
  \caption{Detailed pruning results of multiple evaluation metrics for visual models with different sparsity rates.}
  \label{tab10}
  \centering
  \resizebox{\linewidth}{!}{%
  \begin{tabular}{l c c c c c c c c}
    \toprule
    Method & Sparsity Rate & \makecell{ Pruned Acc \\ (\%)} & \makecell{$\Delta$-Acc \\ (\%)} & \makecell{$\downarrow$ FLOPs \\ (\%)} & \makecell{$\downarrow$ Params \\ (\%)} & \makecell{Speedup  \\ ($\times$)} & \makecell{Throughput \\ (imgs/s)} & \makecell{Latency \\ (ms)}\\
    \midrule
    \multirow{2}{*}{\makecell{ VGG-19 \\ ($A_{\mathrm{Base}}$: 73.62\%)}} 
     & 0.42 & 72.18 & -1.44 & 41.91 & 46.00 & 1.72 & 35306.75 & 1.56   \\
     & 0.84 & 68.34 & -5.28 & 83.49 & 78.59 & 6.06 & 41551.71 & 1.54 \\
    \midrule
    \multirow{2}{*}{\makecell{ ResNet-18 \\ ($A_{\mathrm{Base}}$: 94.36 \%)}} 
     & 0.54 & 94.93 & +0.57 & 53.59 & 39.32 & 2.16 & 37023.11 & 1.61   \\
     & 0.81 & 94.44 & +0.08 & 80.65 & 72.42 & 5.17 & 46138.62 & 1.55   \\
    \midrule
    \multirow{2}{*}{\makecell{ ResNet-56 \\ ($A_{\mathrm{Base}}$: 93.42 \%)}} 
     & 0.54 & 93.65 & +0.23 & 54.22 & 55.11 & 2.18 & 14082.68 & 4.62   \\
     & 0.80 & 91.47 & -1.95 & 79.73 & 81.64 & 4.93 & 14916.72 & 4.41   \\
    \midrule
    \multirow{2}{*}{\makecell{ ResNet-34 \\ ($A_{\mathrm{Base}}$: 73.31 \%)}} 
     & 0.44 & 72.96 & -0.35 & 43.94 & 50.19 & 1.78 & 6039.06 & 3.15   \\
     & 0.64 & 70.14 & -3.17 & 64.09 & 69.01 & 2.79 & 8103.03 & 2.94   \\
    \midrule
    \multirow{2}{*}{\makecell{ ResNet-50 \\ ($A_{\mathrm{Base}}$: 76.15 \%)}} 
     & 0.47 & 76.17 & +0.02 & 46.95 & 44.92 & 1.89 & 2948.76 & 4.38   \\
     & 0.68 & 75.21 & -0.94 & 67.72 & 63.28 & 3.10 & 3353.44 & 3.96   \\
    \midrule
    \multirow{2}{*}{\makecell{ MobileNet-V2 \\ ($A_{\mathrm{Base}}$: 94.53 \%)}} 
     & 0.55 & 95.27 & +0.74 & 54.64 & 51.64 & 2.20 & 18289.72 & 3.51   \\
     & 0.73 & 93.78 & -0.75 & 72.89 & 67.86 & 3.69 & 18795.10 & 3.43   \\
    \midrule
    \multirow{2}{*}{\makecell{ ViT-S\\ ($A_{\mathrm{Base}}$: 87.95 \%)}} 
     & 0.50 & 88.15 & +0.20 & 49.92 & 50.02 & 2.00 & 12538.92 & 4.12   \\
     & 0.60 & 87.52 & -0.43 & 60.06 & 60.14 & 2.50 & 13041.59 & 3.90   \\
    \midrule
    \multirow{2}{*}{\makecell{ DeiT-S\\ ($A_{\mathrm{Base}}$: 79.85 \%)}} 
     & 0.33 & 79.31 & -0.54 & 32.97 & 32.41 & 1.49 & 2880.86 & 3.81   \\
     & 0.50 & 78.20 & -1.65 & 49.90 & 48.89 & 2.00 & 4073.97 & 3.76   \\
    \bottomrule
  \end{tabular}
  }
\end{table*}

\section{Detailed Results}

To illustrate the pruning effectiveness of our method in detail, in Tab. \ref{tab10}, we compare the baseline model across various metrics, including Top-1 accuracy, reduction in the number of FLOPs, reduction in the number of parameters, speedup ratio, throughput, and latency. Our evaluations across CIFAR-10 (ResNet-18, ResNet-56, MobileNet-V2, ViT-S), CIFAR-100 (VGG-19) and ImageNet (ResNet-34, ResNet-50, DeiT-S), and achieve middle and higher two types of sparsity rates. For middle level compression, our method demonstrates exceptional efficiency in balancing performance and model size. In this regime, the pruned models exhibit negligible accuracy degradation, and in several cases, even outperform the original baselines.  For instance, at a sparsity rate of 0.54, ResNet-18 achieves a remarkable 53.59\% reduction in FLOPs, while the accuracy increases by 0.57\%. Similarly, for ResNet-56, our method can improve 0.23\% performance after pruning. or Transformer-based architectures, our method also demonstrates effectiveness. ViT-S achieves a 2.00$\times$ speedup at 0.50 sparsity while gaining 0.20\% in accuracy. Meanwhile, DeiT-S achieves a 1.49$\times$ speedup at a lower sparsity of 0.33, with an accuracy drop of merely 0.54\%.

Under high sparsity settings, our method maintains competitive accuracy. For instance, ResNet-18 achieves a 80.65\% reduction in FLOPs and 72.42\% reduction in parameters and a 5.17$\times$ speedup with a 0.08\% improvement in accuracy. Moreover, for ResNet-50, our method can prune 67.72\% FLOPs and 63.28\% Params with only a 0.94 accuracy gap between pruned and original model. Notably, for lightweight models like MobileNet-V2, our approach even yields a slight decrease in accuracy (-0.75\%) at 0.73 sparsity. These results demonstrate that our method effectively reduces model size and accelerates inference without significantly impacting performance, while exhibiting strong generalizability across a variety of visual models, including CNNs and ViTs.

\end{document}